\documentclass[10pt,twocolumn]{article}
\usepackage[letterpaper,margin=1in,columnsep=0.24in]{geometry}
\usepackage{mathptmx}
\usepackage{titlesec,caption}
\titleformat{\section}{\large\bfseries}{\thesection}{.6em}{}
\titleformat{\subsection}{\normalsize\bfseries}{\thesubsection}{.6em}{}
\titlespacing*{\section}{0pt}{9pt plus 2pt}{4pt}
\titlespacing*{\subsection}{0pt}{7pt plus 2pt}{3pt}
\titlespacing*{\paragraph}{0pt}{5pt}{.5em}
\usepackage[T1]{fontenc}
\usepackage{amsmath,amssymb,graphicx,booktabs,microtype,placeins}
\usepackage[hidelinks,pdfauthor={Gleb Naumkin},pdftitle={Shinshilla: Letter-Level Diffusion Matches a 23M-Parameter Handwriting Generator with 388K Parameters}]{hyperref}
\newcommand{\setup}{\centering\footnotesize\setlength{\tabcolsep}{2pt}\renewcommand{\arraystretch}{1.08}}
\newcommand{\studytitle}{Shinshilla: Letter-Level Diffusion Matches a 23M-Parameter Handwriting Generator with 388K Parameters}
\newcommand{\supstart}{\setcounter{section}{0}\setcounter{table}{0}\setcounter{figure}{0}
\renewcommand{\thesection}{S\arabic{section}}\renewcommand{\thetable}{S\arabic{table}}\renewcommand{\thefigure}{S\arabic{figure}}
\renewcommand{\theHsection}{supp.\arabic{section}}\renewcommand{\theHtable}{supp.\arabic{table}}\renewcommand{\theHfigure}{supp.\arabic{figure}}}

\title{\LARGE\bfseries\studytitle}
\author{Gleb Naumkin\\[3pt]
\normalsize Independent Researcher\\
\small\texttt{gnaumkin213@gmail.com}}
\date{}
\begin{document}
\maketitle
\begin{abstract}
Generating a handwritten word requires aligning a sequence of letters with a much longer sequence of pen movements. Shinshilla moves this alignment step into data preparation. A template segmenter initialized from 238 manually segmented words supplies training examples for a 388,020-parameter diffusion model. The model generates one letter at a time, using the end of the preceding stroke to guide the next one. A frozen classifier encourages legible letters during training. On 2,000 Russian test words from writers seen during training, single samples achieved a mean character error rate (CER) of 0.091 across three training runs. On the 1,802 words supported by both models, CER was 0.089 for Shinshilla and 0.116 for a 22.7M-parameter whole-word generator. Generating a single eight-letter word took 0.37 versus 10.94 seconds on one CPU thread. In a separate comparison on 180 words, selecting among eight complete candidates gave similar CERs of 0.052 and 0.050, respectively. On English BRUSH data, the 355K-parameter variant achieved a single-sample CER of 0.085. Human judgments revealed a trade-off that CER missed. Raters classified 39.6\% of single samples as human handwriting, rising to 63.1\% with selection among eight candidates per letter, compared with 67.7\% for the large model and 80.4\% for genuine handwriting.

\end{abstract}

\section{Introduction}
Online handwriting synthesis converts text into a pen trajectory in a particular writer's style. Recurrent models~\cite{r7}, generators that separate content and style~\cite{r1,r16}, and diffusion models~\cite{r4,r18,r22} can all produce convincing handwriting. Many diffusion systems denoise an entire word jointly. A large model can learn both where each letter belongs and how to draw it. On a pen tablet, the cost of doing both limits the use of these systems in interactive applications.

We set a budget of 500,000 parameters for the networks used by our generator at inference, including its optional letter selector. In preliminary experiments, attention-based models with 0.1--1 million parameters often truncated words or repeated letters, with character error rates (CERs) above 0.5. Their individual letters could still look plausible.

Shinshilla assigns the alignment problem to a segmenter at training time. At inference, the generator knows which letter comes next. Its task is to draw that letter in the writer's style and continue the preceding stroke at the correct height and angle. A shared Transformer learns stroke dynamics across the alphabet. Small letter-specific heads handle differences in shape.

We examine three questions. First, how does this design compare with whole-word models at similar parameter counts and with a much larger deployed model? Second, how much of the gain comes from the letter heads, the preceding stroke and a training loss that rewards recognizability? Third, when generated words become easier for a recognizer to read, do they still look like the writer's own words? We investigate the last question through writer identification, a human study and a page-level analysis of ink density.

\begin{figure*}[t]
\centering
\includegraphics[width=.96\linewidth]{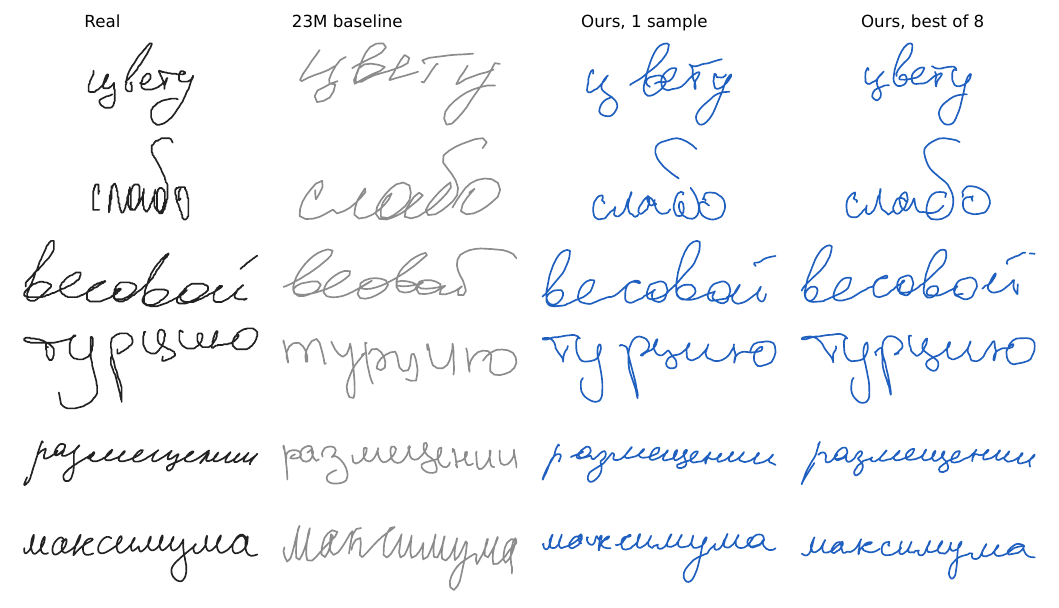}
\caption{Russian test words from writers seen in training. Each row shows the original, the deployed whole-word model conditioned on that writer, a single Shinshilla sample and Shinshilla with selection among eight candidates per letter. We show the first test words of 5--11 letters for which both models produced output.}
\label{fig:ru}
\end{figure*}

\section{Related work}
\paragraph{Online generation.}
Graves~\cite{r7} used a recurrent mixture-density network with attention over the text. DeepWriting~\cite{r1} and Decoupled Style Descriptors (DSD)~\cite{r16} separated the content of a trajectory from its style. Luhman and Luhman~\cite{r18} applied diffusion to handwriting, and ChiroDiff~\cite{r4} extended it to chirographic data. DiffInk~\cite{r22} generates entire lines with a 243M-parameter latent diffusion Transformer. Public datasets include English pen trajectories in IAM-OnDB~\cite{r17} and BRUSH~\cite{r16}. Cyrillic resources include scanned handwriting in HKR~\cite{r21} and isolated characters in RHT~\cite{r13}.

\paragraph{Characters and lines.}
Diff-Writer~\cite{ren2023diffwriter} uses diffusion to draw individual Chinese characters in the style of a few examples. InkFormer-Char~\cite{pan2026inkformer} draws them autoregressively. For Chinese text lines, Ren et al.~\cite{ren2025layout} predict glyph positions before synthesizing strokes by diffusion. Cursive writing also requires joining adjacent letters.

\paragraph{Letter-level synthesis.}
Earlier methods assembled segmented glyphs into words~\cite{r26}. The Cursive Transformer~\cite{r9} trained a 0.44M-parameter model on one writer. BoundInk~\cite{r24} predicts each character from the preceding one using explicit boundaries. Shinshilla likewise generates letters in sequence. It conditions on the last 16 points of the preceding letter and denoises all points of the next letter jointly, including the connecting stroke. The model shares its weights across writers and can adapt to a new writer from a small reference set.

\paragraph{Recognition and editing.}
Offline handwriting generators use recognizers to encourage readable images~\cite{r2,r3,r6,r14,r20}. Our loss acts on the predicted clean trajectory of a single letter at low noise. The classifier supplies gradients during training and incurs no sampling cost, unlike classifier guidance~\cite{r5}. For editing, Zitnick~\cite{r27} averaged strokes with earlier examples from the same writer, and Korovai et al.~\cite{r15} studied on-device text alignment. Section~\ref{sec:edit} examines how much of an existing trajectory we can change while preserving the writer's style.

\section{Method}
\subsection{Data and letter segmentation}
Writers used a stylus to copy prompted Russian words in a handwriting application. Each sample is a sequence of points $(x,y,t,\mathrm{pen})$. We retained writers with at least 100 words. The split contained 46 training writers and eight held-out writers, seven of whom had enough words for adaptation experiments. A hash assigned each training writer's words to the training or test set. This yielded 14,336 training words, 3,512 test words from seen writers and 1,263 words from unseen writers.

\begin{figure}[tbp]
\centering
\includegraphics[width=\linewidth]{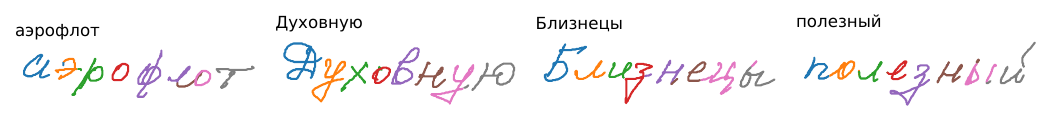}
\caption{Automatic segmentation of Russian words. Each color denotes one letter. A delayed stroke takes the color of the letter it overlaps horizontally.}
\label{fig:cuts}
\end{figure}

We manually marked boundaries in 106 words from one writer and 132 from five others. These 238 words supplied the initial letter templates. For a word of $n$ letters, dynamic programming selects $n-1$ cuts. To score a segment for letter $c$, we minimize over templates of $c$ the sum of an embedding distance, a relative-length penalty $0.5|\log(\ell_{\rm seg}/\ell_{\rm tpl})|$ and a penalty of 0.08 for a template from a different writer. Horizontal overlap assigns delayed strokes to letters (Figure~\ref{fig:cuts}).

On held-out words manually segmented for the first writer, 95.5\% of predicted cuts fell within a quarter of a letter width of the annotated boundary. The original segmentation protocol specifies trimming two points at each end of a letter. The archived training script reads precomputed boundaries and does not itself apply this trim.

\subsection{Letter-level diffusion}
We resample each letter to 56 points, express its coordinates relative to the preceding letter's endpoint and normalize them. Following DDPM~\cite{r11}, a denoiser $f_\theta$ estimates the clean letter $\hat{x}_0$ from a noisy trajectory $x_t$ and conditioning variables $b$. These encode the current letter $c$, both neighboring letters, a learned writer vector (72 dimensions in the Russian checkpoint), the start height above the baseline, a word-initial flag and the last 16 points of the preceding letter. The last points specify the direction and height of the join.

\paragraph{Shared body and letter heads.}
A four-layer pre-normalized Transformer of width 72 with four attention heads operates on the 56 letter points and 16 context points. We add a global conditioning embedding to the time embedding. The case-folded letter indexes one of 34 heads. Each head uses 5,504 parameters for layer-wise FiLM modulation~\cite{r23} and a rank-32 correction to the output projection. The shared body has 200,884 parameters. The generator stores $200{,}884+34\times5{,}504=388{,}020$ parameters and uses 206,388 for any one letter.

\paragraph{Training.}
We predict the clean signal with $T=200$ diffusion steps. The squared reconstruction error assigns weights $(1,1,0.5,0.5)$ to the two coordinates, the stroke-start flag and the delayed-stroke flag, respectively. A velocity term $0.5\|\Delta\hat{x}_0-\Delta x_0\|^2$ penalizes errors in consecutive coordinate differences. We drop the stroke context for 15\% of batches and the writer embedding for 10\%, allowing generation without a writer reference. We train for 60,000 steps with AdamW, batches of 512, a one-cycle schedule and an exponential moving average of the weights with decay 0.999.

\paragraph{Recognizability loss.}
Reconstruction alone can produce ambiguous shapes. We train a contextual classifier $g$ with 115,908 parameters on letter points, neighbors, preceding strokes, writer and height. We freeze its weights and decode the predicted clean letter to points while retaining gradients. For $t/T<0.5$ we add
\begin{equation}
\mathcal{L}_{\rm rec}=0.1\,\mathrm{CE}\bigl(g(\hat{x}_0,b),c\bigr).
\label{eq:rec}
\end{equation}
The default schedule delays the loss until 20\% of training is complete. For the final 10,000-step continuation from a converged generator, the archived configuration enables the loss from the start. We discard $g$ at inference.

\paragraph{Sampling and assembly.}
We generate letters from left to right with 40 deterministic DDIM steps per letter~\cite{r25}. Each letter begins at the end of the preceding main stroke. We keep delayed strokes separate and use each writer's median letter heights for vertical placement.

For $K=8$ we draw eight candidates at each position. A separate convolutional classifier with 84,180 parameters identifies 93.3\% of case-folded real test letters and has an additional class for broken letters trained on corrupted examples. We minimize
\[
-\log p(c)+2p(\mathrm{broken})+0.3\bar d,
\]
where $\bar d$ measures normalized mean distance to the other candidates. The evaluation code also supports an overlap penalty (Appendix~\ref{sec:archive}). The generator and selector together have 472,200 parameters. For $K=1$ the generator runs alone.

\section{Experiments}
\paragraph{Metrics.}
We measure CER and exact-word accuracy with a convolutional recurrent CTC recognizer~\cite{r8} trained independently on 14,962 real words. Its CER on its real-word test set is 0.078. A second in-house recognizer gives the same ranking and serves as a selector in a separate experiment. We resample real and generated trajectories in the same way. On the seen-writer evaluation set, resampling increases real-word CER from 0.071 to 0.075. We therefore use the resampled words as our reference. A writer-identification network trained on real examples from the writers under evaluation measures style fidelity. With $m$ writers, chance accuracy is $1/m$.

\paragraph{Deployed baseline.}
The application uses a whole-word diffusion Transformer with 22,738,436 parameters, eight layers, width 384, FiLM conditioning, cross-attention to text and a 64-dimensional style vector. Our implementation uses the shipped weights and matches the reference forward pass to within $5.5\times10^{-6}$. We use 60 deterministic steps, classifier-free guidance~\cite{r10} of 1.5 and a trajectory length predicted from the character count. The model accepts at most 14 letters, covering 1,802 of the 2,000 Russian test words. An earlier snapshot of the application corpus supplied its 34 training writers. Overlap with our test set could favor this model. Conditioning on its trained writer slots gives 0.116 CER, compared with 0.128 for averaged style.

\subsection{Main results}
\begin{table}[tbp]
\setup
\begin{tabular*}{\linewidth}{@{\extracolsep{\fill}}lrrrr@{}}
\toprule
Model & Params & CER & Exact & Unseen\\
\midrule
Real, raw & -- & .071 & 60.7 & .173\\
Real, resampled & -- & .075 & 59.1 & --\\
\midrule
\multicolumn{5}{@{}l}{\emph{One sample}}\\
Whole word & 22.74M & .116 & 44.6 & .122\\
Shinshilla & 388K & .091 & 53.0 & .107\\
Wide ($r=48$) & 467K & .084 & -- & --\\
Tiny & 130K & .110 & -- & --\\
\midrule
\multicolumn{5}{@{}l}{\emph{Eight candidates per letter, selector included}}\\
Shinshilla & 472K & .049 & 71.0 & .048\\
Tiny & 214K & .062 & 64.6 & .061\\
\bottomrule
\end{tabular*}
\caption{Russian CER and exact-word accuracy (\%) on seen writers, with unseen-writer CER in the final column. The deployed model covers 1,802 of 2,000 seen-writer words. The main Shinshilla rows average three runs on seen writers. Unseen evaluations use different subsets as detailed in the text.}
\label{tab:ru}
\end{table}

On all 2,000 seen-writer words, Shinshilla reaches $0.091\pm0.003$ CER across three training seeds (0.088, 0.093 and 0.093), with 53.0\% exact words (Table~\ref{tab:ru}). On the 1,802 words common to both models, CER is 0.089 for Shinshilla and 0.116 for the baseline. In a separate writer-level analysis with seed 0 and the in-house recognizer, the baseline had higher CER for 32 of 44 writers. Its mean excess was 0.023 (95\% writer-bootstrap interval 0.007--0.038).

Selecting from eight samples per letter reduces CER to $0.049\pm0.003$ on all 2,000 words and 0.048 on the common subset. The resulting letters can be easier to read than real ones. Slant, width and loop shape still vary across writers (Figure~\ref{fig:ru}). Section~\ref{sec:human} examines how often readers judge the output to be human.

The unseen-writer results use the unconditional embedding without adaptation. We evaluate letter selection on 1,000 words and the deployed baseline on 1,263. The single-sample result of 0.107 uses 40 words from each of seven writers, whose real words score 0.185. These rows describe different test populations.

\begin{table}[tbp]
\setup
\begin{tabular*}{\linewidth}{@{\extracolsep{\fill}}rrrrr@{}}
\toprule
$X$ & Whole word & Shinshilla & Difference & 95\% CI\\
\midrule
1 & .117 & .100 & $+.018$ & $[-.012,.045]$\\
2 & .084 & .071 & $+.013$ & $[-.015,.041]$\\
4 & .059 & .056 & $+.003$ & $[-.018,.025]$\\
8 & .050 & .052 & $-.002$ & $[-.023,.019]$\\
\bottomrule
\end{tabular*}
\caption{Selection among $X$ complete words on 180 words from 41 seen writers. Differences are baseline CER minus Shinshilla CER, rounded separately. Confidence intervals use a writer bootstrap.}
\label{tab:equal}
\end{table}

\paragraph{Same selection rule for both models.}
We ask each generator for $X$ complete words, with no selection within a word. The in-house recognizer picks the candidate whose transcription is closest to the target, and the independent recognizer scores it. On this smaller set, the interval for the single-sample difference includes zero (Table~\ref{tab:equal}). Both models improve as $X$ increases. At $X=8$, the observed CERs are close, with a difference of $-0.002$ and a 95\% interval from $-0.023$ to $0.019$. This comparison does not establish statistical equivalence.

\begin{table}[tbp]
\setup
\begin{tabular*}{\linewidth}{@{\extracolsep{\fill}}lrrr@{}}
\toprule
Model & Params & GMAC & Seconds\\
\midrule
DiffInk, 5 steps, 1 pass & 257M & 68 & 1.37\\
DiffInk, 5, guided with prefix & 257M & 272 & 4.79\\
DiffInk, 20 steps & 257M & 1,088 & 19.00\\
Whole word, 60 steps & 22.7M & 472 & 10.94\\
Shinshilla, $K=1$ & 388K & 5 & 0.37\\
Shinshilla, $K=8$ & 472K & 40 & 2.10\\
\bottomrule
\end{tabular*}
\caption{Cost per eight-letter word on one laptop CPU thread in PyTorch, batch size one. $K$ counts candidates per letter. DiffInk uses random weights for timing only.}
\label{tab:cost}
\end{table}

\paragraph{Cost.}
An eight-letter word approximates the mean test length. One sample costs about five billion multiply-accumulates (40 steps, eight letters and 72 trajectory tokens per letter). The baseline uses 60 steps, two guidance passes and 196 tokens. At 0.37 versus 10.94 seconds, the single-sample speedup is $29.6\times$ (Table~\ref{tab:cost}). Batching eight candidates for each letter raises latency by a factor of 5.7. These timings do not measure the complete-word selection protocol of Table~\ref{tab:equal}.

For comparison, we time the DiffInk~\cite{r22} denoiser from its released configuration, with a 242.9M-parameter Transformer, a 14.6M-parameter autoencoder and a latent sequence of length 56. We use the same CPU thread and random weights. The original system generates Chinese lines and reports speed on a workstation GPU.

\subsection{Training on the same split}
\begin{table}[tbp]
\setup
\begin{tabular*}{\linewidth}{@{\extracolsep{\fill}}lrrrrr@{}}
\toprule
Generator & Params & Steps & CER & Exact & Unseen\\
\midrule
Matched & 440K & 60K & .295 & 15.7 & .350\\
Matched & 21.6M & 60K & .223 & 22.8 & .273\\
Deployed & 22.7M & -- & .116 & 44.6 & .122\\
Shinshilla & 388K & 70K & .091 & 53.0 & .107\\
\midrule
\multicolumn{6}{@{}l}{\emph{Eight complete candidates on 500 words}}\\
Matched & 440K & 60K & .182 & 34.6 & --\\
Matched & 21.6M & 60K & .155 & 35.4 & --\\
\bottomrule
\end{tabular*}
\caption{Russian retraining experiment. Matched whole-word models use the Shinshilla training split. The deployed row is an external reference. Metrics follow Table~\ref{tab:ru}. The lower rows use the rule in Table~\ref{tab:equal}.}
\label{tab:matched}
\end{table}

We train two whole-word Transformers from scratch on the same split as Shinshilla. They use FiLM on time and writer, cross-attention to text, velocity prediction and the deployed sampling recipe. One has four layers of width 80 (440K parameters), the other eight layers of width 384 (21.6M).

At a similar size, the whole-word model's CER is more than three times that of Shinshilla (0.295 versus 0.091). Increasing its size to 21.6M parameters lowers CER to 0.223 (Table~\ref{tab:matched}). We observe skipped, repeated or merged letters in long words even when individual shapes look plausible. These errors are consistent with a difficulty in alignment. The training durations, objectives and conditioning also differ, so the comparison cannot isolate the generation unit completely. The deployed model outperforms both retrained models and remains our main reference.

\subsection{English}
\begin{table}[tbp]
\setup
\begin{tabular*}{\linewidth}{@{\extracolsep{\fill}}lrrrr@{}}
\toprule
Model & Params & CER & Exact & Unseen\\
\midrule
Real, resampled & -- & .064 & 75.9 & .085\\
Deployed & 22.7M & .138 & 56.1 & .132\\
Matched & 440K & .256 & 36.0 & .251\\
Matched & 21.7M & .226 & 41.2 & .229\\
DSD~\cite{r16} & 31.3M & .233 & 50.8 & .230\\
Shinshilla, $K=1$ & 355K & .085 & 70.8 & --\\
Shinshilla, $K=8$ & 438K & .048 & 82.3 & .040\\
\bottomrule
\end{tabular*}
\caption{English BRUSH results. CER and exact-word accuracy (\%) refer to seen writers. The last column gives unseen-writer CER. The main sets contain 2,000 and 1,000 words. DSD uses 500 words from each set.}
\label{tab:en}
\end{table}

\begin{figure}[tbp]
\centering
\includegraphics[width=\linewidth]{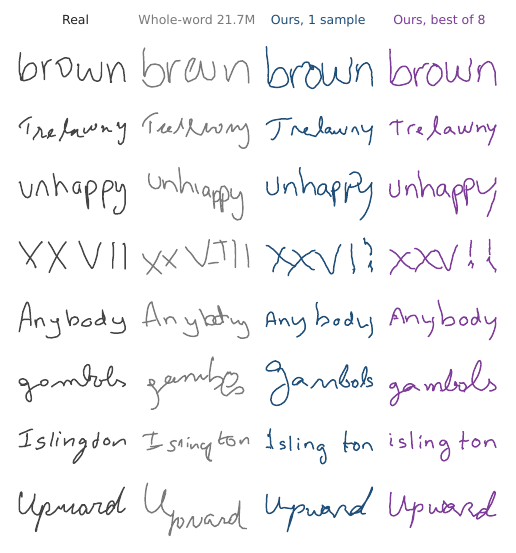}
\caption{First English test words of 5--11 letters from seen writers. Columns show real words, the 21.7M whole-word model trained on BRUSH, and Shinshilla with one and eight candidates per letter. Capital letters remain difficult.}
\label{fig:en}
\end{figure}

BRUSH~\cite{r16} provides per-point character labels, so we use its boundaries directly. We train on 67,471 words from 150 writers and hold out 20 other writers. The English alphabet needs 26 heads, reducing the generator to 355K parameters. An independently trained English recognizer with a test CER of 0.065 scores the output.

Single samples reach 0.085 CER, compared with 0.064 on resampled real words. With eight candidates per letter, CER falls to 0.048 (Table~\ref{tab:en}). Whole-word models trained on the same split for 60,000 steps reach 0.256 and 0.226. We omit whole-word reranking because the same English recognizer would select and score its outputs. The deployed English model was trained on application data. Capitals are rare in BRUSH, and the generator often renders them in lower case, as in \emph{XXVII} and \emph{Islington} (Figure~\ref{fig:en}).

We evaluate the released DSD checkpoint with the authors' code and style references from the 12 demo writers. Its training split may overlap our test words. On the same 500 seen and 500 unseen words used for DSD, the matched 21.7M model scores 0.217 and 0.225, respectively.

\subsection{What makes a small generator legible?}
\begin{table}[tbp]
\setup
\begin{tabular*}{\linewidth}{@{\extracolsep{\fill}}lrrrrr@{}}
\toprule
& & \multicolumn{2}{c}{Without loss} & \multicolumn{2}{c}{With loss}\\
\cmidrule(lr){3-4}\cmidrule(l){5-6}
Architecture & Size & $K{=}1$ & $K{=}8$ & $K{=}1$ & $K{=}8$\\
\midrule
Shared network & 400K & -- & .146$^\dagger$ & .099 & .048\\
Separate networks & 498K & -- & .260 & .128 & .085\\
Letter heads & 388K & .281 & .118 & .088 & .047\\
Wide ($r{=}48$) & 467K & -- & -- & .084 & .043\\
Small ($56,24$) & 242K & .304 & .117 & .102 & .049\\
Tiny ($40,16$) & 130K & .345 & .163 & .110 & .062\\
\midrule
No stroke tail & 388K & .321 & .141 & -- & --\\
No context & 388K & .342 & .158 & -- & --\\
\bottomrule
\end{tabular*}
\caption{Russian seen-writer CER with and without the loss in Eq.~\eqref{eq:rec}. Sizes count generator weights. Pairs give width and rank. The heads control uses 1,000 words after a 10K-step continuation. $^\dagger$Earlier 60K-step run scored by the in-house recognizer. The separate networks use 14.6K parameters each and also receive distillation from the heads model in the last two columns.}
\label{tab:ablate}
\end{table}

\begin{figure}[tbp]
\centering
\includegraphics[width=\linewidth]{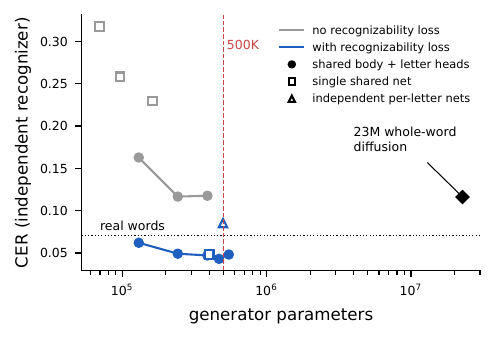}
\caption{Russian CER with selection among eight candidates per letter as a function of generator size. The vertical line marks 500K parameters. The horizontal line marks the real-word reference.}
\label{fig:scale}
\end{figure}

\paragraph{Recognizability.}
Continuing the heads model for 10,000 steps with the classifier loss reduces single-sample CER from 0.281 to 0.088. The control continued for the same duration without the loss stays at 0.281 (Table~\ref{tab:ablate}). Without the loss, choosing the medoid of eight samples gives 0.214 and classifier selection gives 0.112 in a separate comparison. A recognizer-based oracle over four candidates reaches 0.072. With the loss, best-of-eight CER is 0.047, 0.055 and 0.078 for weights of 0.1, 0.3 and 1.0, respectively.

\paragraph{Sharing across letters.}
In a matched 60,000-step comparison without the loss, the in-house recognizer scores the heads model at 0.102 and the single shared network at 0.146. Independent letter networks cannot share the stroke dynamics learned from frequent letters. With the loss, a single shared network nearly catches up to the heads model at $K=8$ (0.048 versus 0.047). The difference is larger for single samples (0.099 versus 0.088). The heads model also activates only 206K parameters per letter.

\paragraph{Size and context.}
Without the loss, shared networks of 69K, 96K and 162K parameters reach CERs of 0.318, 0.258 and 0.230. With the loss, the heads model achieves 0.062 at 130K parameters and 0.043 at 467K (Figure~\ref{fig:scale}). Further widening to 546K yields 0.048.

Removing the previous stroke's tail while keeping neighboring letter identities increases best-of-eight CER from 0.118 to 0.141 on seen writers and from 0.120 to 0.168 on unseen writers. Removing all context raises these values to 0.158 and 0.201. We observe joins at the wrong height and overlapping letters.

\subsection{Personalization to new writers}
\begin{figure}[tbp]
\centering
\includegraphics[width=.95\linewidth]{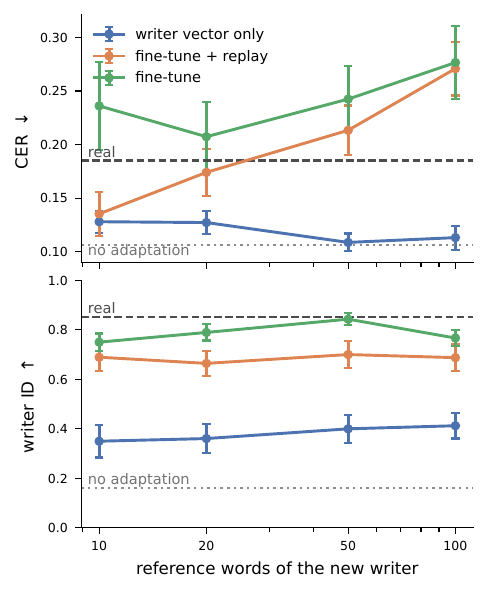}
\caption{Adaptation to seven unseen writers with $K=1$. Points show the mean and bars show the standard error across writers. The upper panel shows CER and the lower panel shows writer identification.}
\label{fig:adapt}
\end{figure}

Given $N$ reference words, we fit only a new writer embedding, fine-tune all weights for 800 steps, or fine-tune with replay. With replay, half of each batch comes from other training writers. Figure~\ref{fig:adapt} uses 40 disjoint test words for each of seven unseen writers, with chance identification of 14.3\%.

Fitting only an embedding preserves legibility (CER 0.11--0.13) but gives 35--41\% writer identification. Full fine-tuning raises identification to 75--84\% and CER to 0.21--0.28. Replay with ten reference words gives 69\% at a CER of 0.135. In English, replay with ten words gives 45\% at 0.075, compared with 65\% at 0.081 for real words.

\begin{table}[tbp]
\setup
\begin{tabular*}{\linewidth}{@{\extracolsep{\fill}}lrrrr@{}}
\toprule
Method & Params & CER & WID & Minutes\\
\midrule
Real & -- & .164 & 81.6 & --\\
Whole word, none & 22.7M & .135 & 17.0 & --\\
Whole word, vector & 22.7M & .382 & 46.8 & 0.5\\
Whole word, LoRA & 22.7M & .221 & 53.9 & 3.4\\
Shinshilla, none & 472K & .051 & 15.7 & --\\
Fine-tuning + replay & 472K & .109 & 45.2 & 0.5\\
Writer-aware selection & 472K & .098 & 53.2 & 2.2\\
\bottomrule
\end{tabular*}
\caption{Second split with six unseen writers, 100 reference words and 40 test words each. Writer identification (WID, \%) averages five judge seeds, with 16.7\% chance. Time is per writer on an RTX 4090. Shinshilla uses $K=8$.}
\label{tab:wid}
\end{table}

For a comparison with the deployed model, we evaluate its style vector and LoRA with replay~\cite{r12}. We selected settings from 32 variants on a first split and evaluated them on a second split with new reference and test words (Table~\ref{tab:wid}). The six-writer experiment uses selection and differs from the seven-writer experiment in Figure~\ref{fig:adapt}.

With replay and ordinary selection, Shinshilla reaches 45.2\% identification. Retaining the frozen classifier loss during fine-tuning and adding the distance to the closest same-letter reference to the selection score raises identification to 53.2\%, close to LoRA's 53.9\%. CER is 0.098 versus 0.221. The writer-aware score requires reference examples but adds no trainable weights.

\subsection{Editing a writer's own ink}\label{sec:edit}
We segment a real word, add noise up to level $s$ and denoise each letter in sequence following SDEdit~\cite{r19}. Each edit continues from the preceding edited letter. We freeze the generator and fit a writer embedding. Across 280 words from seven unseen writers, editing at $s=0.2$ reduces CER from 0.185 to 0.119. Full regeneration ($s=1$) gives 0.102 but reduces writer identification from 42\% to 19\%.

When the recognizer supplies the text and we accept an edit only if the word reads at least as well as before, CER is 0.114. The acceptance rule reduces the fraction of previously correct words damaged by editing from 29\% to 6\%. Blending with the writer's mean letter~\cite{r27} gives 0.218 CER.

\subsection{Human judgments of handwriting}\label{sec:human}
Thirteen native speakers of Russian each rated 80 word images on a four-point scale from definitely human to definitely machine. The study rotated four conditions across 160 words, with 20 trials per condition for each participant. All 13 participants met the prespecified inclusion criteria. Of 1,144 responses, 1,040 were primary judgments, 52 were attention checks and 52 were hidden repeats. All attention checks passed, and 44 repeats received a judgment on the same side of the scale.

Readers classified 80.4\% of genuine words, 67.7\% of whole-word baseline outputs, 63.1\% of selected Shinshilla outputs and 39.6\% of single Shinshilla samples as human. The difference between selected outputs and the baseline was $-4.6$ percentage points (original 95\% interval $-22$ to $+12$). This interval allows substantial differences in either direction. Single samples scored 28.1 points below the baseline (interval $-46$ to $-12$). Appendix~\ref{sec:ratings} gives participant counts and recomputed intervals.

\subsection{Page-level ink clumps}
Crowded letters, overlapping strokes and closed loops form dark regions when words are laid out on a page. We rasterize pages with the writer's x-height and line pitch, then blur them with a Gaussian of approximately one x-height. We define the \emph{hot share} as the fraction of inked area whose blurred darkness exceeds a threshold fixed on one real page before comparison.

For one writer, three handwritten essays yielded a hot share of 0.004. After adaptation on 200 isolated words from the same writer, the generated text scored 0.020 despite its lower CER (0.034--0.043 versus 0.128--0.157). Stretching, spacing adjustments and a stroke-crossing penalty had little effect. At a common x-height, isolated prompts had a hot share of 0.73 compared with 0.09 for words cut from the essays. This difference suggests that the collection task itself may affect density. The word and page measurements have different denominators (Appendix~\ref{sec:page}).

\section{Limitations}
The recognizers and writer-identification network are learned proxies. A low CER can reward conventional shapes at the expense of a writer's distinctive forms. The human study includes only 13 participants, and the matched-selection study covers 180 words. We did not extensively tune the retrained whole-word models. The Russian training corpus is private, and segmentation relied on 238 manually cut words. Capital letters remain difficult in English. Page density was assessed for a single writer.

\section{Conclusion}
Moving alignment into training-data preparation lets a 388K-parameter generator draw one letter at a time. A classifier loss makes single samples more legible, while the preceding stroke guides the next join. On the common Russian test subset, single-sample CER was 0.089 versus 0.116 for the 22.7M-parameter model. Whole-word selection narrowed the difference on a smaller subset. Human ratings and page density reveal remaining problems with realism, especially when the generator learns a writer's style from isolated prompts.

\section*{Data and code availability}
The appendix records the evaluation settings, participant-level counts and the scope of the reproducibility materials. We release code, generated examples, aggregate metrics and pseudonymized ratings. We withhold the original Russian pen trajectories and all trained weights, including writer embeddings. Appendix~\ref{sec:archive} details which results readers can reproduce.

\section*{Use of generative AI}
The author used Claude to assist with coding, running experiments, and drafting and editing the manuscript, including the related work section. ChatGPT assisted with editing and typesetting this preprint. The author takes responsibility for the content.

\FloatBarrier
\clearpage
\supstart
\section*{Appendix}
\section{Rating study}\label{sec:ratings}
Each participant saw one version of each of 80 primary words. We rotated versions over 160 words and interleaved four attention checks and four hidden repeats. The response scale was (1) definitely human, (2) probably human, (3) probably machine and (4) definitely machine. The first two responses count as human. A repeat agreed if both responses fell on the same side of the scale, regardless of confidence.

\begin{table}[htbp]
\setup
\begin{tabular*}{\linewidth}{@{\extracolsep{\fill}}lrrrrrr@{}}
\toprule
ID & Real & 23M & $K=8$ & $K=1$ & Checks & Repeats\\
\midrule
P01 & 19 & 13 & 16 & 14 & 4 & 4\\
P02 & 18 & 19 & 11 & 3 & 4 & 4\\
P03 & 10 & 8 & 13 & 9 & 4 & 3\\
P04 & 16 & 10 & 13 & 3 & 4 & 4\\
P05 & 11 & 11 & 8 & 4 & 4 & 3\\
P06 & 17 & 18 & 18 & 12 & 4 & 4\\
P07 & 14 & 10 & 14 & 6 & 4 & 3\\
P08 & 19 & 18 & 18 & 16 & 4 & 3\\
P09 & 14 & 14 & 5 & 8 & 4 & 4\\
P10 & 17 & 11 & 6 & 2 & 4 & 3\\
P11 & 15 & 13 & 12 & 5 & 4 & 3\\
P12 & 20 & 16 & 14 & 11 & 4 & 3\\
P13 & 19 & 15 & 16 & 10 & 4 & 3\\
\midrule
Total & 209 & 176 & 164 & 103 & 52 & 44\\
Trials & 260 & 260 & 260 & 260 & 52 & 52\\
\bottomrule
\end{tabular*}
\caption{Counts of human judgments out of 20 per condition. The last two columns count correct attention checks and same-side repeat pairs, each out of four.}
\label{tab:people}
\end{table}

\paragraph{Eligibility.}
We excluded the author's pilot and kept the last response when participants submitted a position more than once. The prespecified exclusion rules were two or more human judgments on the four jittered-word checks, a median response time below 700 milliseconds over first presentations including checks, or fewer than 40 primary judgments. All 13 participants completed 88 positions and met these criteria (Table~\ref{tab:people}).

\paragraph{Uncertainty.}
We resampled participants and words independently with replacement. Within a replicate, each observation receives the product of the participant and word multiplicities. The same draws apply across conditions. We computed the human-response fraction for each condition, subtracted the baseline fraction and took the 2.5th and 97.5th percentiles across 20,000 replicates with seed 0. Only primary trials enter these estimates. Leaving out one person at a time changes the selected-sample contrast by at most 3.37 points.

\begin{table}[htbp]
\setup
\begin{tabular*}{\linewidth}{@{\extracolsep{\fill}}lrrr@{}}
\toprule
Comparison & Estimate & Original & Recomputed\\
\midrule
$K=8$ vs.\ 23M & $-4.6$ & $[-22,12]$ & $[-21.3,11.9]$\\
$K=1$ vs.\ 23M & $-28.1$ & $[-46,-12]$ & $[-44.6,-11.4]$\\
\bottomrule
\end{tabular*}
\caption{Shinshilla minus the whole-word baseline in percentage points. The last columns compare the original 95\% intervals with the crossed bootstrap from the archived trials.}
\label{tab:ci}
\end{table}

\section{Segmentation and generation details}
The segmenter represents each template by 24 points equally spaced in arc length. It centers the shape and divides by its root-mean-square radius. Length is measured relative to the mean letter length in the source word. When a labeled word is evaluated, its own templates are excluded. Short strokes drawn behind the current writing position are assigned by their horizontal location.

The Russian generator uses 56 points for the letter and 16 samples along the final segment of the preceding main stroke, spanning at most 1.2 x-heights. A conditioning token brings the sequence length to 73. Each point encodes two coordinates, a stroke-start flag and a delayed-stroke flag. The decoder appends delayed strokes after assembling the main path. The sampling script uses an overlap penalty of weight 3 with a distance threshold of 0.12 x-heights and disables optional height snapping.

\begin{table}[htbp]
\setup
\begin{tabular*}{\linewidth}{@{\extracolsep{\fill}}lrrr@{}}
\toprule
Run & Resampled real & $K=1$ & $K=8$\\
\midrule
Russian, seed 0 & .0754 & .0876 & .0470\\
Russian, seed 1 & .0754 & .0930 & .0515\\
Russian, seed 2 & .0754 & .0926 & .0471\\
English, BRUSH & .0640 & .0851 & .0481\\
\bottomrule
\end{tabular*}
\caption{Archived CER by training run on 2,000 seen-writer words per language. Here $K$ always counts candidates per letter.}
\label{tab:seeds}
\end{table}

\begin{figure*}[t]
\centering
\begin{minipage}[t]{.486\linewidth}
\centering\small\textbf{Russian}\par\smallskip
\includegraphics[width=\linewidth]{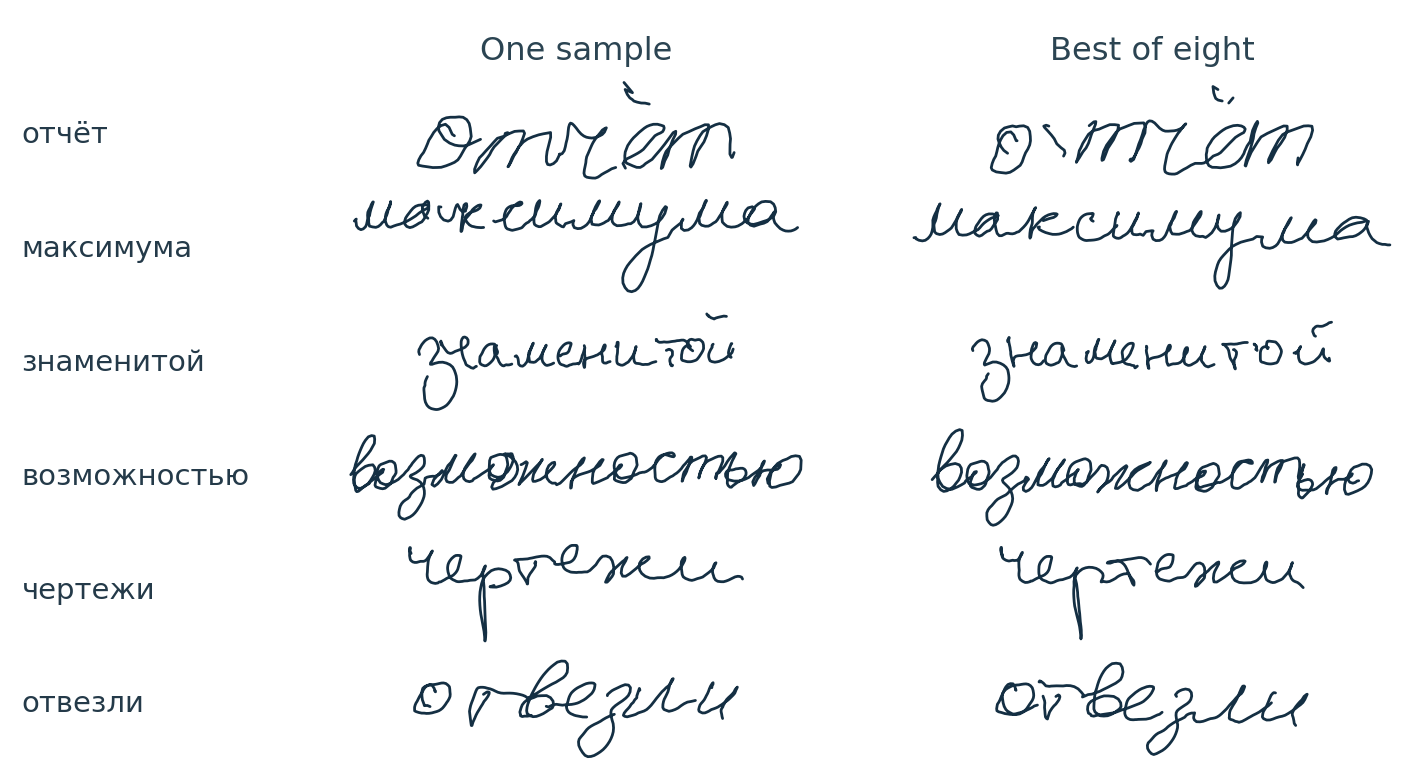}
\end{minipage}\hfill
\begin{minipage}[t]{.486\linewidth}
\centering\small\textbf{English (BRUSH)}\par\smallskip
\includegraphics[width=\linewidth]{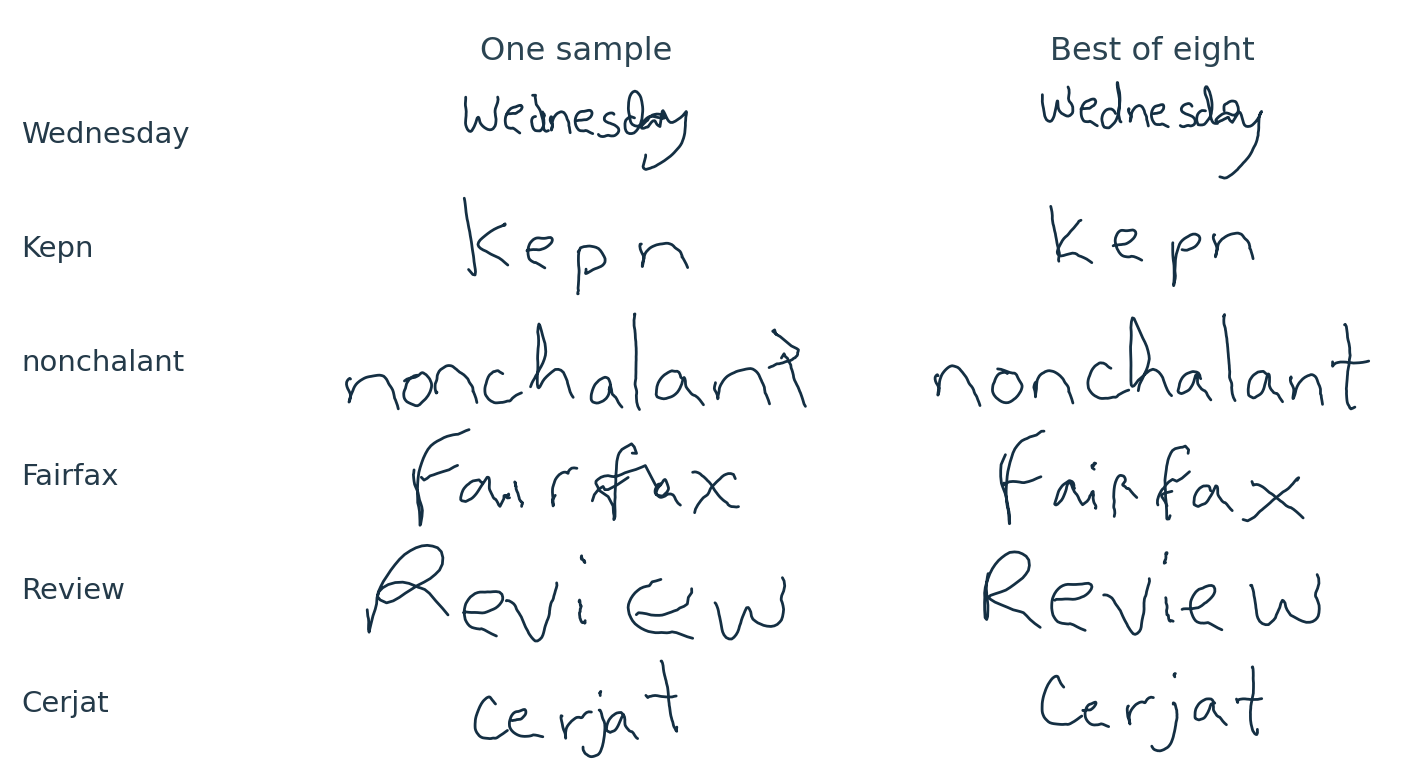}
\end{minipage}
\caption{Examples 13--18 from the 24 archived pairs in each language, in their original order. Each pair shares the target, writer and spatial scale. The first rendering uses one sample per letter and the second uses eight candidates per letter.}
\label{fig:extra}
\end{figure*}

\section{Page-level measurements}\label{sec:page}
The three handwritten essays contain about 1,000 words. The writer's x-height was 3.66 pt. We used a Gaussian blur with $\sigma=3.7$ pt and counted regions where blurred darkness exceeded the page background by 73 intensity levels on a 0--255 scale. The calibration used one real page. The generated page used a stroke-jaggedness penalty and light trajectory smoothing.

The full-page measurement divides hot inked area by total inked area and gives 0.004 for handwriting and 0.020 for generated text. The separate comparison between isolated prompts and essay crops uses individual words at matched x-height. The reported CER range for the handwritten reference comes from the writer's Chekhov essay.

\section{Scope of the archived materials}\label{sec:archive}
\paragraph{Russian model.}
We provide the implementation and training settings for the 388,020-parameter generator. We withhold all checkpoints to limit reuse of individual writing styles. The writer embedding table has 44 pseudonymous slots and one unconditional slot, each with 72 components. The initial corpus split counted 46 training writers. The aggregate records do not establish a one-to-one mapping between the split and the retained checkpoint slots. We could not verify whether the retained selector was the one used in the final evaluation.

\paragraph{Replication limits.}
The archived response records support recomputing Tables~\ref{tab:people} and~\ref{tab:ci}. We provide generated trajectories and aggregate scores for both languages. Generating new samples or rescoring the examples with the original models requires the corresponding weights. Repeating training also requires the private word shards, manual labels and original split. The final writer-identification comparison requires the second six-writer split, its reference words and matched outputs. The page rasters, ink mask and executable clump-scoring pipeline were unavailable. Table~\ref{tab:seeds} and Figure~\ref{fig:extra} summarize the archived results and samples.

\section{Participation and consent}
\paragraph{Word raters.}
Before the study, participants read the information below in Russian, answered both background questions and selected the consent checkbox. Participation was voluntary. The study proceeded without independent ethics review. During planning, the author did not assess whether formal review was required. Rating records contain pseudonymous IDs without names or contact information.

\paragraph{Participant information, translated from Russian.}
This study is for a research paper on handwriting generation. You will see 88 words and choose one of four answers for each. This takes 4--5 minutes. You can pause and return using the same code.

We record your code number (without your name), your answers, your response time for each word and your answers to the two questions below. The data are used only in de-identified form and may be published with the paper. You can stop at any time. To have your answers deleted, contact the person who sent you your code.

The first question asked whether Russian was the participant's native language, a language spoken fluently as a non-native speaker, or neither. The second asked about professional involvement with handwriting as a teacher, calligrapher, handwriting examiner or developer of recognition or generation systems. The required checkbox read \emph{I am at least 18 years old, have read the information above and agree to participate.}

\paragraph{Handwriting contributors.}
Writers supplied prompted pen trajectories in a separate collection. Mobile forms 0.1 and 0.2 described an open research dataset and recognition training. Version 0.4 explicitly included generation and a personal model, required adult confirmation and offered a training-only option. Version 0.5 separated personal use, shared training and permission to distribute original samples. Browser form 0.1 described recognition. Versions 0.2 and 0.3 included generation, and version 0.3 added adult confirmation.

The training export retained labels, trajectories and writer and sample identifiers. It omitted the collection client, form version and individual sharing choices. The export alone cannot establish which permissions apply to a specific sample. The original Russian trajectory dataset is excluded from the archive.

\end{document}